# SAIS-Net: Structure-Aware Instance Segmentation Network for Robotic Embryo Biopsy

Lin Wang[a,1], Jiehua Li[a,1], Huixi Li[b], Sheng Zhang[c], Jiaxi Wang[a], Yu Chen[a], Feng Yang[a], Sheng Yao[a,*]

*[a]Guangdong Provincial Key Laboratory of Medical Image Processing, Guangdong Province Engineering Laboratory for Medical Imaging and Diagnostic Technology, and the School of Biomedical Engineering, Southern Medical University, Guangzhou, Guangdong 510515, China*

*[b]Center for Reproductive Medicine, Department of Obstetrics and Gynecology, Nanfang Hospital, Southern Medical University, Guangzhou, Guangdong 510515, China*

*[c]Department of Cell Biology, School of Basic Medical Sciences, Southern Medical University, Guangzhou 510515, China*

**Abstract**

Accurate identification and localization of individual blastomeres and robotic micromanipulation end-effectors are essential for robotic cleavage-stage embryo biopsy in preimplantation genetic testing (PGT). However, dense blastomere overlap, indistinct boundaries, and redundant instance predictions challenge reliable visual perception. In this study, we propose a Structure-Aware Instance Segmentation Network (SAIS-Net) for integrated instance and semantic segmentation of embryo biopsy scenes. First, a structure-aware encoder combines local morphological features with image-level spatial context to predict the existence probability and identity embedding of each blastomere candidate. Second, a quality estimator evaluates the suitability of each candidate region for mask prediction. A determinantal point process (DPP)-based instance selector integrates existence probabilities, identity similarities, and quality scores to select representative candidates for distinct blastomeres. Third, a coarse-to-fine mask generator is designed and progressively refines the instance masks of the selected candidates. In parallel, a semantic segmentation branch delineates the overall blastomere region, the zona pellucida, the holding pipette, and the biopsy pipette. We built an EmbryoBiopsy dataset comprising 493 microscopic images with 2,016 annotated blastomeres and further evaluate the proposed SAIS-Net on the public CleavageEmbryo dataset. SAIS-Net achieves an average precision (AP) of 76.03% and an average recall (AR) of 83.95% on the self-built EmbryoBiopsy dataset, and an AP of 82.53% and an AR of 87.70% on the public CleavageEmbryo dataset. These results demonstrate the effectiveness of SAIS-Net in distinguishing overlapping substructures of cleavage-stage embryos and providing visual information for robotic embryo biopsy.

## 1. Introduction

In vitro fertilization (IVF) has become one of the predominant assisted reproductive technologies for treating infertility, while preimplantation genetic testing (PGT) in IVF is a cutting-edge procedure used to identify genetic abnormalities in embryos (De Rycke et al., 2020). As illustrated in Fig. 1, the PGT workflow encompasses multiple steps, and cleavage-stage embryo biopsy takes place on Day 3 of IVF (ESHRE PGT Consortium and SIG-Embryology Biopsy Working Group et al., 2020) for genetic testing for aneuploidy (PGT-

* Corresponding author. E-mail address: yaosheng@smu.edu.cn (S. Yao).

[1]These authors contributed equally to this article.

A), monogenic disorders (PGT-M), and structural rearrangements (PGT-SR). Manual embryo biopsy, as a form of cell surgery, suffers from several critical limitations, including operator-dependent variability, limited precision, and reduced reproducibility (Lu et al., 2011). By integrating computer vision for automation, robotic embryo biopsy offers significant advantages in precision, reproducibility, and workflow efficiency (Shan et al., 2023; Wong and Mills, 2019; Yao et al., 2020).

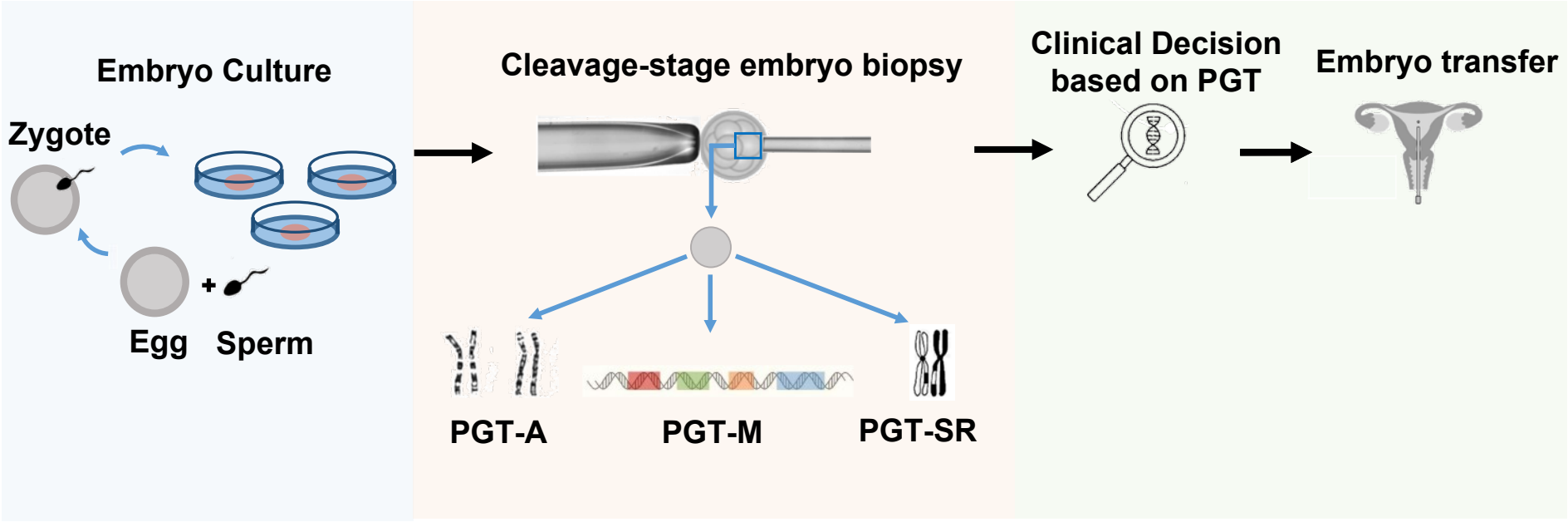

Fig. 1. Overview of preimplantation genetic testing (PGT) workflow in IVF, including embryo culture; embryo biopsy for PGT-A, PGT-M, and PGT-SR; and clinical decision based on PGT results for embryo transfer.

Integrating artificial intelligence for target detection and decision support remarkably enhances robotic system performance by enabling automated recognition and evaluation of biological features. In robotic embryo biopsy, a fundamental computer vision task is to perform pixel-wise semantic and instance segmentation of microscopic images. This provides precise spatial localization of the embryo and individual blastomeres, which is crucial for safer, more reproducible biopsy procedures and more reliable robotic automation (Molina et al., 2025). However, current research has mainly focused on semantic segmentation or classification for the embryos as a whole (AlSaad et al., 2025; Yang et al., 2024), which overlooks the challenge of segmenting tightly adherent and morphologically variable blastomeres. As shown in Fig. 2, instance segmentation (Zhang et al., 2024) enables precise differentiation and measurement of distinct embryos and their internal structures, thereby providing quantitative embryo assessments and detailed visual feedback for robotic navigation (Diakiw et al., 2022; Stringer et al., 2021). Nevertheless, current instance segmentation approaches (Auriemma Citarella et al., 2026; Rong et al., 2023) remain tailored to discrete biological structures like cells or nuclei. Moreover, holding and biopsy pipettes would interact with embryos during embryo biopsy. The existing methods are insufficient for the simultaneous segmentation of embryonic substructures and robotic end-effectors under vague boundaries and dense overlaps.

To address these challenges, we propose a Structure-Aware Instance Segmentation Network (SAIS-Net) for accurate instance segmentation of overlapping blastomeres and visual perception in robotic embryo biopsy. The main contributions of this study are summarized as follows:

(1) A structure-aware encoder is proposed to combine local morphological features with image-level spatial context through multi-head cross-attention. The encoder predicts an existence probability and an identity embedding for each candidate region to distinguish individual blastomeres in densely overlapping scenes.

(2) A quality estimator and a DPP-based instance selector are developed to identify representative candidate regions for distinct blastomeres. By jointly considering candidate existence, identity similarity, and region quality, the proposed selector suppresses redundant predictions while preserving overlapping blastomeres.

(3) An integrated instance segmentation framework is developed for robotic embryo biopsy scenes. The framework generates individual blastomere masks while simultaneously segmenting the overall blastomere region, the zona pellucida, and the holding and biopsy pipettes. An EmbryoBiopsy dataset containing 493 manually annotated microscopic images is constructed. All images in the EmbryoBiopsy dataset were acquired using a 20× objective with Hoffman modulation contrast (HMC) and annotated at the pixel level for both embryonic structures and micromanipulation end-effectors. Meanwhile, SAIS-Net is evaluated on both the self-built EmbryoBiopsy and the public CleavageEmbryo datasets (C. Zhang et al., 2025). SAIS-Net achieves the highest overall AP and AR among the evaluated methods on both datasets.

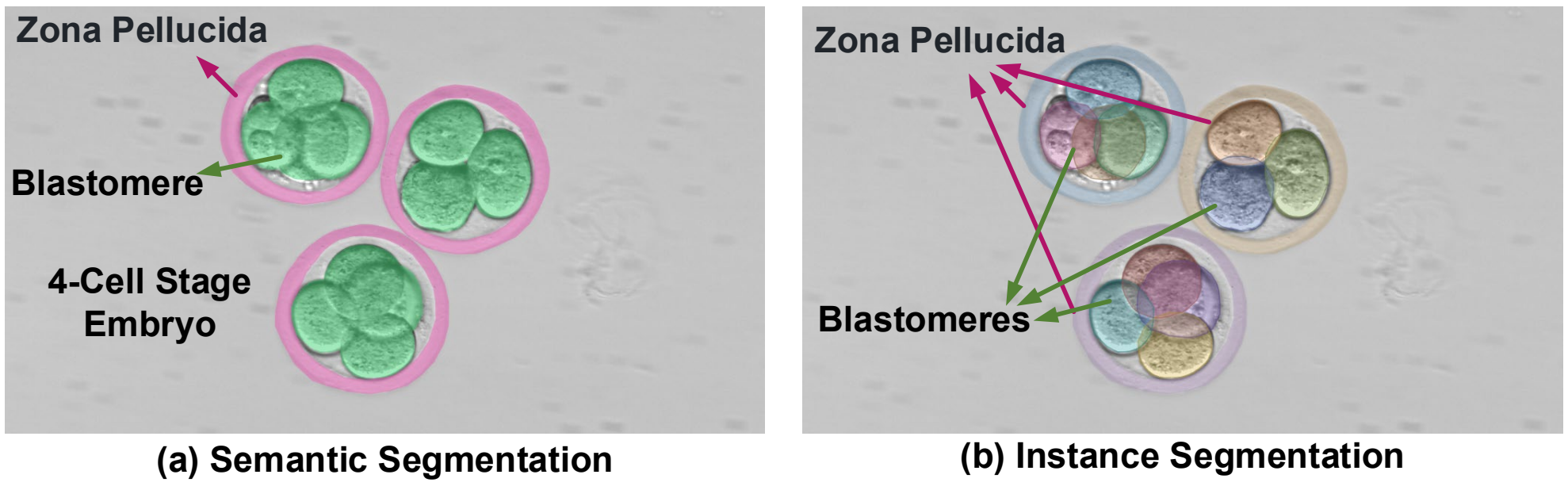

Fig. 2 Comparison between semantic and instance segmentation of cleavage-stage embryos under bright-field microscopy. (a) Semantic segmentation assigns the same class label to all blastomeres. (b) Instance segmentation distinguishes individual blastomeres using separate masks. Different colors indicate different instances.

## 2. Related work

This section reviews approaches relevant to image segmentation in robotic embryo biopsy. We investigate instance segmentation approaches for cellular analysis and robotic end-effector segmentation. These approaches provide a foundation for addressing the unique challenges in embryo biopsy.

### *2.1. SSegmentation for Cellular Analysis*

Segmentation decomposes cellular structures into biologically meaningful sub-components at the pixel level, providing fine-grained morphological and spatial cues essential for cell assessments (Schmidt et al., 2018) and precise robotic navigation (Kirillov et al., 2020). Semantic segmentation approaches for cleavage-stage embryos assign pixel-level category labels (e.g., blastomere, zona pellucida, background) over the entire field without distinguishing instances (Yang et al., 2024). Although computationally efficient and effective at capturing regional semantics, they cannot resolve touching or overlapping blastomeres, which are common in cleavage-stage embryos, limiting their use in downstream quantitative or manipulative tasks.

Detection-guided segmentation approaches are widely used as alternatives. These approaches first localize structures via bounding-box proposals (Han et al., 2024), then predict instance-specific masks within each region (Chen et al., 2018). They leverage explicit localization priors but remain vulnerable to detection failures in low-contrast or crowded embryonic scenes. Moreover, region-of-interest alignment and resizing operations often introduce geometric distortion, hindering accurate recovery of irregular blastomere contours with vague boundaries.

Instance segmentation approaches further advance capability by simultaneously distinguishing individual blastomeres and predicting dense masks (Jang et al., 2023; Sun et al., 2026; S. Zhang et al., 2025), often within a unified architecture (Chen et al., 2019). Compared with semantic segmentation, it achieves better separation of adjacent cells (Huang et al., 2021). However, most existing instance segmentation approaches focus on whole-object delineation and rarely address hierarchical decomposition of embryos into constituent substructures, such as individual blastomeres and the surrounding zona pellucida. Recent work explored unified architectures that jointly perform instance discrimination (Chen et al., 2025) and substructure decomposition in a single forward pass (Ruan et al., 2019), often using multi-scale features, attention (Li et al., 2022), or dedicated part-prediction branches (Du et al., 2023). Despite progress in semantic labeling and object separation, current approaches rarely achieve efficient integration of instance-level discrimination with fine-grained segmentation of embryonic substructures under biopsy conditions characterized by dense arrangement and vague boundaries. These limitations motivate the need for dedicated instance-aware part segmentation, which is discussed in the following subsection.

### *2.2. Instance-Aware Segmentation for Cellular Structures*

Instance-aware segmentation delineates semantic substructures within each instance. Bottom-up approaches to part segmentation first generate semantic part maps, then group them into instances using edge guidance or graph-based reasoning (Zhang et al., 2019). These approaches preserve finer boundary details but struggle to distinguish adjacent instances in dense arrangements (Cutler et al., 2022). On the other hand, top-down approaches to part segmentation extend detection-based segmentation by replacing mask heads with part-aware heads. For example, Parsing R-CNN (Yang et al., 2020, 2019) and CP-Net (W. Chen et al., 2024) integrate instance and semantic segmentation to accurately delineate the parts of each object. However, these approaches inherit the limitations of ROI alignment, which introduces geometric distortion during resizing. For embryonic substructures like blastomeres and the zona pellucida, with vague boundaries and irregular shapes, this distortion compromises contour delineation, which is critical for biopsy guidance.

Two-stage approaches combine the strengths of both paradigms. M-CE2P (Ruan et al., 2019) used edge-enhanced segmentation followed by bipartite matching. SCHP (Li et al., 2022) refines predictions and labels cyclically for improved accuracy. Such designs improve part accuracy and instance consistency. However, the dual architectures incur overhead and are susceptible to spatial misalignment (Bolya et al., 2022), limiting real-time suitability (Hafiz and Bhat, 2020) in robotic environments (Qin et al., 2020). Attention and multiscale fusion enhance segmentation for small targets with vague boundaries. MSCA-Unet (Z. Chen et al., 2024) embeds multiscale modules and channel attention to emphasize discriminative features, improving localization and boundary delineation while reducing false positives. However, these approaches lack instance-aware representations, making them unsuitable for distinguishing individual instances.

In summary, in cleavage-stage embryo images, candidate regions corresponding to the same blastomere and those corresponding to different blastomeres may exhibit similar spatial overlap. Consequently, suppression strategies based solely on spatial overlap may either remove valid instances or retain redundant predictions. Furthermore, candidate regions with similar localization accuracy may differ considerably in their suitability for mask prediction. These observations motivate the joint consideration of blastomere identity and candidate region quality during instance selection. As a result, distinguishing individual blastomeres with indistinct boundaries and extensive overlap remains a challenge for existing instance segmentation approaches. To address this problem, we propose SAIS-Net to learn blastomere identity and select representative regions for accurate instance segmentation, while a parallel semantic segmentation branch delineates surrounding structures.

## 3. Method

Figure 3 illustrates the overall architecture of our proposed SAIS-Net for robotic embryo biopsy. A ResNet-50 backbone (He et al., 2016) and a feature pyramid network (FPN) (Lin et al., 2017) extract multiscale features from the input image. The FPN generates five feature maps from $P_0$ to $P_4$, each with 256 channels. The region proposal network (RPN) (Ren et al., 2017) then uses all five pyramid levels $P_0$-$P_4$, while $P_0$-$P_3$ are used for the region of interest (RoI) feature extraction and subsequent feature representation. Cascade R-CNN (Cai and Vasconcelos, 2018) then generates candidate regions. To distinguish individual blastomeres in overlapping regions, we propose a structure-aware candidate selector that combines local morphological features with image-level spatial context. We further introduce a region quality estimation module to assess the suitability of each candidate region for mask prediction. A determinantal point process (DPP)-based instance selector (Kim et al., 2020; Some et al., 2020) is designed that combines the predicted existence probabilities, identity similarities, and quality scores to select a representative region for each blastomere. RefineMask (Zhang et al., 2021) predicts an instance mask for each selected region. In parallel, a semantic segmentation branch segments the overall blastomere region, the zona pellucida, and the holding and biopsy pipettes. The following subsections describe the design of each module.

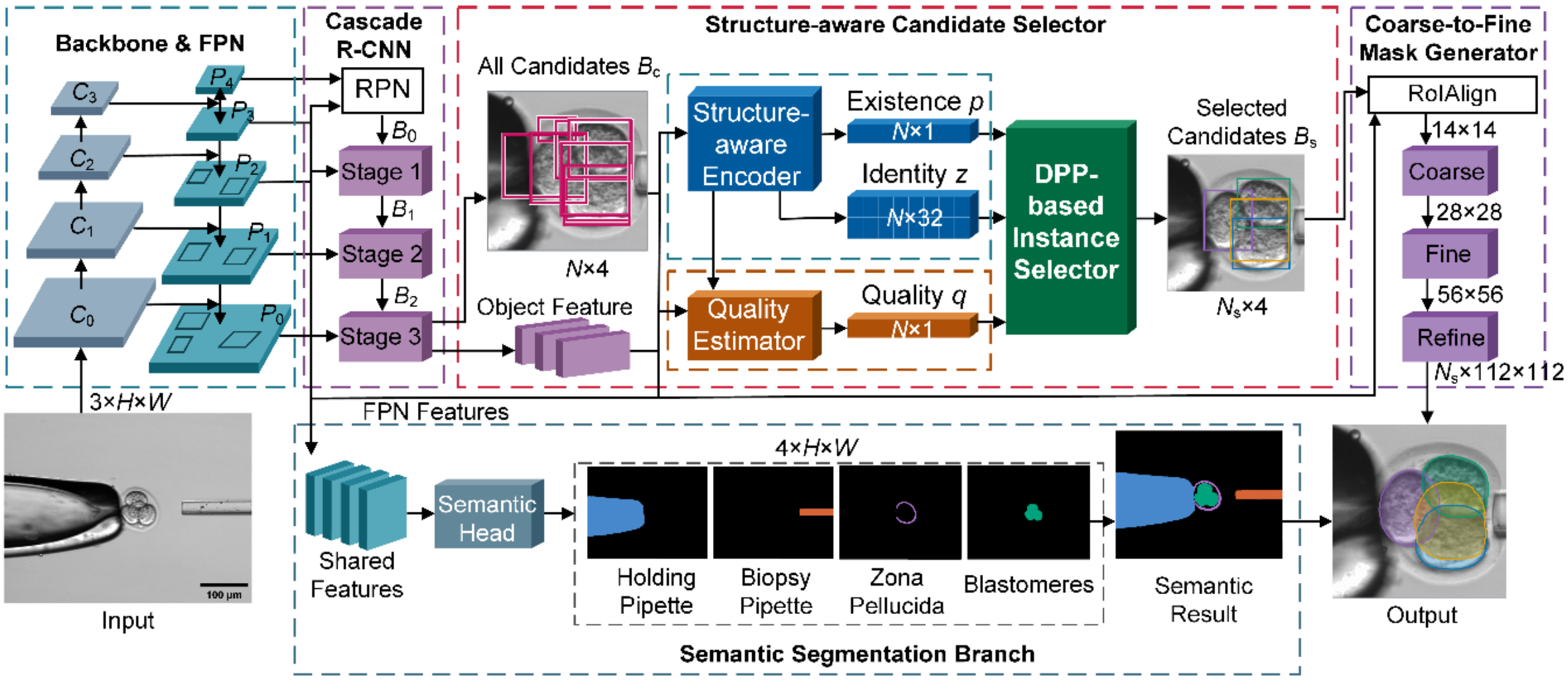

Fig. 3. Overall architecture of the proposed Structure-Aware Instance Segmentation Network (SAIS-Net). Cascade R-CNN generates candidate boxes $B_c$ from multiscale features extracted by ResNet-50 and FPN. The structure-aware candidate selector comprises a structure-aware encoder, a quality estimator, and a DPP-based instance selector. The selected candidate boxes $B_s$ are passed to the coarse-to-fine mask generator for individual blastomere segmentation. In parallel, the semantic segmentation branch delineates the overall blastomere region, the zona pellucida, and the holding and biopsy pipettes.

## *3.1. Structure-aware encoder design*

The structure-aware encoder aims to distinguish individual blastomeres in overlapping regions, as illustrated in Fig. 4. In bright-field images of cleavage-stage embryos, the contours of neighboring blastomeres are often indistinct due to their semitransparency. A candidate region containing parts of neighboring blastomeres may resemble an individual blastomere. Moreover, candidate regions of the same blastomere and those of different blastomeres may have similar degrees of spatial overlap. Therefore, we design a structure-aware representation learning to determine whether a candidate region corresponds to an individual blastomere and whether two candidate regions correspond to the same blastomere. Image-level spatial context may provide complementary information about blastomere contours beyond each candidate region. To incorporate this information, we combine local morphological features extracted from each RoI with multiscale features of the entire image through cross-attention.

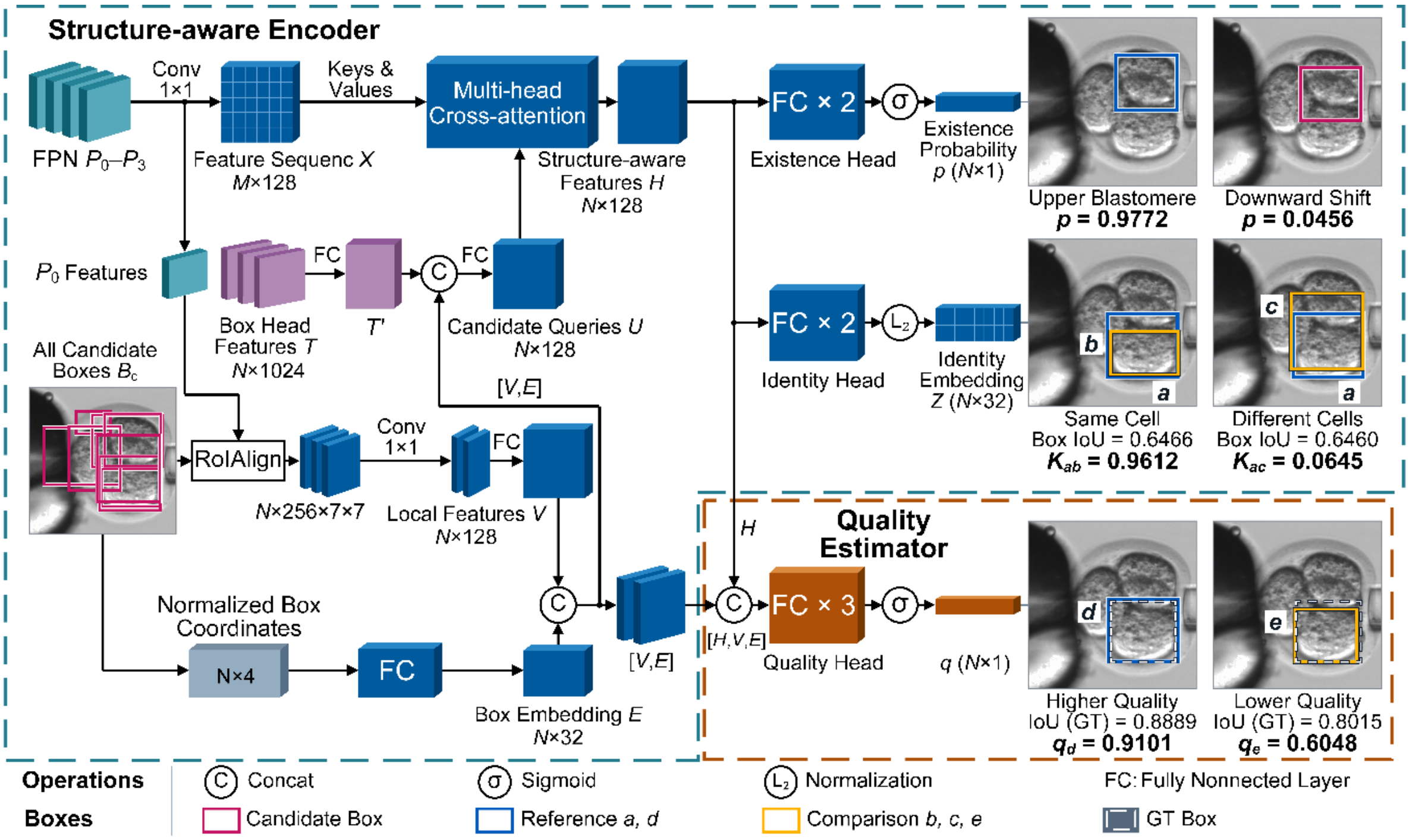

Fig. 4. Architecture of the structure-aware encoder and quality estimator. The structure-aware encoder combines local features, box embeddings, and box head features with multiscale image features through multi-head cross-attention. The existence and identity heads predict existence probabilities and identity embeddings, respectively. The quality estimator predicts the suitability of each candidate region for mask prediction. The examples on the right illustrate differences in existence probability, identity similarity, and region quality among candidate regions with overlapping bounding boxes. White dashed boxes indicate ground-truth bounding boxes.

After the RPN generates an initial set of candidate boxes $B_0$ from the multiscale FPN features as shown in Fig. 3, three successive box regression stages of Cascade R-CNN progressively refine these candidate boxes denoted as $B_1$, $B_2$, and then $B_c$. To preserve candidate regions corresponding to different but overlapping blastomeres, we retain all candidate boxes as $B_c$ and their corresponding 1024-dimensional features from the final box head, as shown in Fig. 4. For each candidate $b_i$, RoIAlign extracts a $7 \times 7$ feature map within its candidate box from $P_0$ of the FPN. The $1 \times 1$ convolutional layer and a fully connected layer transform the feature map into a 128-dimensional local morphological feature $v_i$. The normalized coordinates of $b_i$ are encoded into a 32-dimensional position embedding $e_i$. The local morphological feature $v_i$, position embedding $e_i$, and projected box-head feature are concatenated and passed through a fully connected layer to generate the query $u_i$.

Feature maps $P_0$ to $P_3$ are projected to 128 channels, flattened, and concatenated into a feature sequence $X$. Position and pyramid-level embeddings are added to distinguish spatial locations and scales. With $u_i$ as the query and $X$ as both the keys and values, the 128-dimensional structure-aware representation $h_i$ is obtained by

$$h_i = \mathrm{LN}(u_i + \mathrm{MHA}(u_i, X, X)) \tag{1}$$

where MHA denotes multi-head cross-attention with four attention heads, and LN denotes layer normalization.

Two parallel heads, each consisting of two fully connected layers, predict an existence probability $p_i$ and a 32-dimensional identity embedding $z_i$ from $h_i$. A sigmoid function is applied to the output of the existence head to obtain $p_i$, which indicates whether candidate region $i$ corresponds to an individual blastomere. As shown in Fig. 4, the existence probabilities of the upper blastomere candidate region and the shifted candidate region containing parts of neighboring blastomeres are 0.9772 and 0.0456, respectively, despite a box intersection over union (IoU) of 0.6329 between them. The existence probability $p_i$ is supervised using a class-balanced binary cross-entropy loss $\mathcal{L}_p$.

The identity embedding $z_i$ is normalized to unit length. The identity similarity $K_{ij}$ between candidate regions $i$ and $j$ is defined as

$$K_{ij} = (z_i^T z_j)^2 \tag{2}$$

A high value of $K_{ij}$ indicates that the two candidate regions are likely to correspond to the same blastomere, whereas a low value indicates that they are likely to correspond to different blastomeres.

## *3.2. Quality estimator design*

Although multiple candidate regions may correspond to the same blastomere, their suitability for mask prediction may differ. As shown in Fig. 4, candidate regions d and e both closely match the ground-truth box, with box IoUs of 0.8889 and 0.8015, respectively. However, the upper part of the blastomere contour lies outside candidate region e, which may lead to an incomplete instance mask. We therefore estimate region quality before selecting a representative region.

Even with a high box IoU, indistinct contours between neighboring blastomeres may lead to inaccurate instance masks. We therefore use both the box IoU and mask IoU to supervise region quality estimation.

Let $b_i$ denote the candidate box and $m_i$ the corresponding instance mask generated by RefineMask during selection learning, and let $u$ index an annotated blastomere. The joint IoU $J_{iu}$ is defined as

$$J_{iu} = \min(\mathrm{IoU}(b_i, b_u^*), \mathrm{IoU}(m_i, m_u^*)) \tag{3}$$

where $b_u^*$ and $m_u^*$ denote the ground-truth box and instance mask of blastomere $u$, respectively. The joint IoU $J_{iu}$ is high only when both $b_i$ and $m_i$ closely match the annotations of the same blastomere.

As shown in Fig. 4, the quality estimator takes the structure-aware feature $h_i$, local morphological feature $v_i$, and box embedding $e_i$ as inputs. These features are concatenated into a 288-dimensional feature vector and passed through a quality head consisting of three fully connected layers followed by a sigmoid function to predict the quality score $q_i$. The predicted quality scores for candidate regions d and e are 0.9101 and 0.6048, respectively, consistent with the difference in their coverage of the target blastomere.

During selection learning, the quality loss $\mathcal{L}_q$ employs Smooth L1 regression to supervise $q_i$ using the joint IoU $J_{iu}$ in Eq. (3) for the assigned blastomere. An additional penalty limits overestimation for candidate regions whose joint IoUs with all annotated blastomeres are below 0.50. During inference, $q_i$ is predicted directly from the candidate region features.

## *3.3. Identity- and quality-aware DPP-based instance selector*

Conventional non-maximum suppression (NMS) removes redundant candidate regions according to their spatial overlap. In cleavage-stage embryos, a low IoU threshold may suppress a candidate region corresponding to a neighboring blastomere. In contrast, a high IoU threshold may retain redundant candidate regions of the same blastomere. Adjusting the IoU threshold according to the degree of overlap does not directly distinguish these two cases.

To select a representative region for each blastomere, we replace the final NMS step in Cascade R-CNN with DPP-based instance selection.

As shown in Fig. 5, the identity similarities $K_{ij}$ in Eq. (2) form a positive semidefinite identity kernel $K$. For each candidate region $i$, we define the candidate weight $w_i = p_i \exp(q_i)$ to combine its existence probability $p_i$ and quality score $q_i$. The DPP kernel $L$ is defined as:

$$L_{ij} = \sqrt{w_i w_j} K_{ij} \tag{4}$$

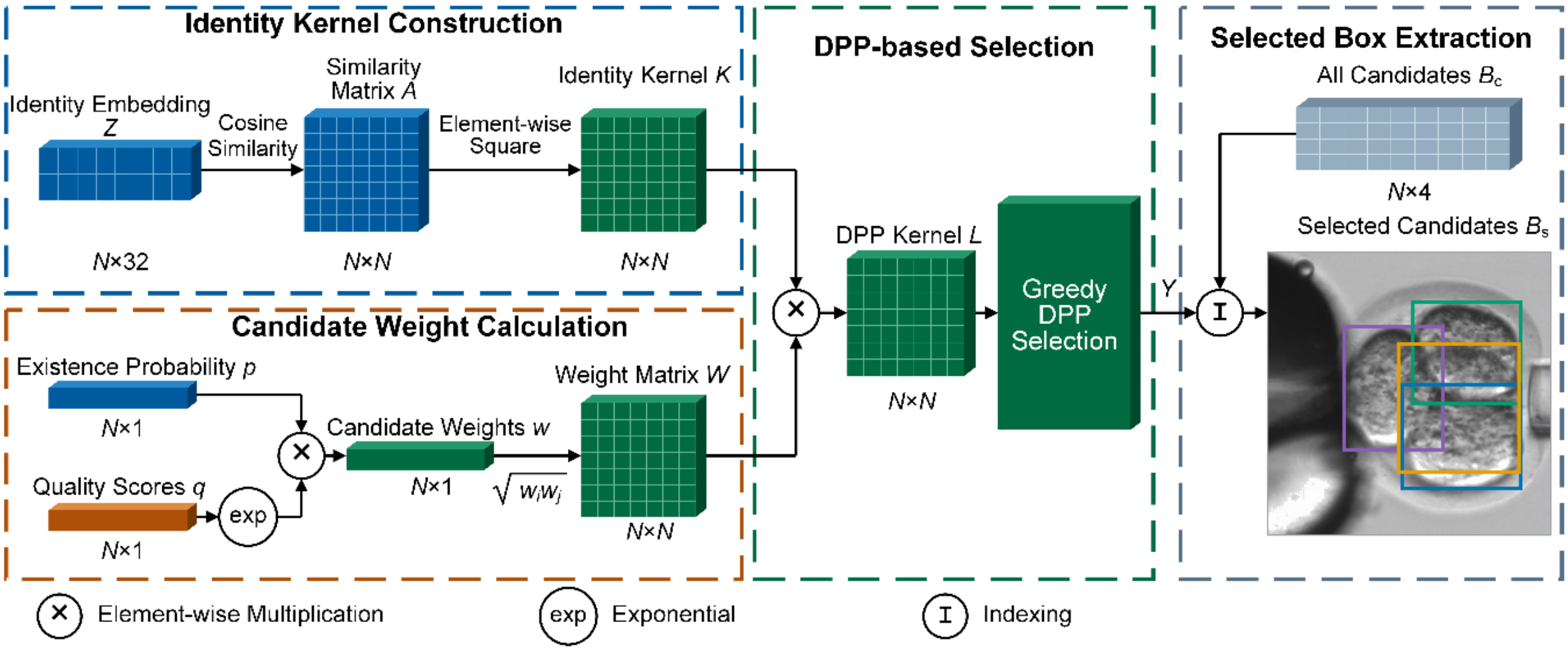

Fig. 5. Architecture of the DPP-based instance selector. The identity kernel $K$ is constructed from the squared cosine similarities between identity embeddings. The candidate weights $w$ are calculated from existence probabilities and quality scores. The weight matrix $W$ and identity kernel $K$ are combined through element-wise multiplication to obtain the DPP kernel $L$. Greedy DPP selection produces an index set $Y$, which is used to extract the selected candidate boxes $B_s$ from $B_c$.

Let $Y$ denote the selected set of candidate region indices, and $L_Y$ and $K_Y$ the corresponding principal submatrices of $L$ and $K$, respectively. The determinant of $L_Y$ measures the combined candidate weights and identity diversity of the selected set (Kulesza and Taskar, 2012). The selection gain $\Delta_i(Y)$ of an unselected candidate region $i$ is defined as

$$\Delta_i(Y) = \frac{\det(L_{Y \cup \{i\}})}{\det(L_Y)} = w_i r_i(Y) \tag{5}$$

where $r_i(Y) = \det(K_{Y \cup \{i\}})/\det(K_Y)$ is the identity term, and the determinant of an empty submatrix is defined as one. Since $K_{ii} = 1$, the selection gain $\Delta_i(Y)$ reduces to $w_i$ when $Y$ is empty.

The identity term $r_i(Y)$ measures the contribution of candidate region $i$ to the identity diversity of the selected set $Y$. When $Y$ contains only candidate region $j$, it reduces to $r_i(Y) = 1 - K_{ij}^2$. If only candidate region a in Fig. 4 were selected, the identity terms for candidate regions b and c would be approximately 0.076 and 0.996, respectively. Thus, the selection gain of candidate region b would be substantially reduced, whereas that of candidate region c would remain close to its candidate weight.

Starting from an empty selected set $Y$, we select the candidate region with the largest selection gain $\Delta_i(Y)$ at each iteration and update the selection gains of the remaining candidate regions according to Eq. (5). For inference at a fixed operating point, instance selection terminates when the largest remaining selection gain does not exceed a threshold $\tau$ determined on the validation set. As shown in Fig. 5, the selected index set $Y$ is used to extract the corresponding candidate boxes from $B_c$. The resulting selected boxes are denoted by $B_s$, where $N_s$ is the number of selected candidates. These boxes are subsequently passed to the coarse-to-fine mask generator for instance mask prediction.

### *3.4. Instance and semantic segmentation with a coarse-to-fine mask generator*

Accurate blastomere segmentation requires fine-grained spatial information to delineate indistinct blastomere contours. As shown in Fig. 6, RoIAlign extracts a $14 \times 14$ feature map for each selected region from the FPN. Two $3 \times 3$ convolutional layers followed by a $1 \times 1$ convolutional layer produce an initial instance mask. Three successive semantic fusion modules (SFMs) progressively increase the mask resolution to $28 \times 28$, $56 \times 56$, and $112 \times 112$, while reducing the feature channels from 256 to 128, 64, and 32, respectively.

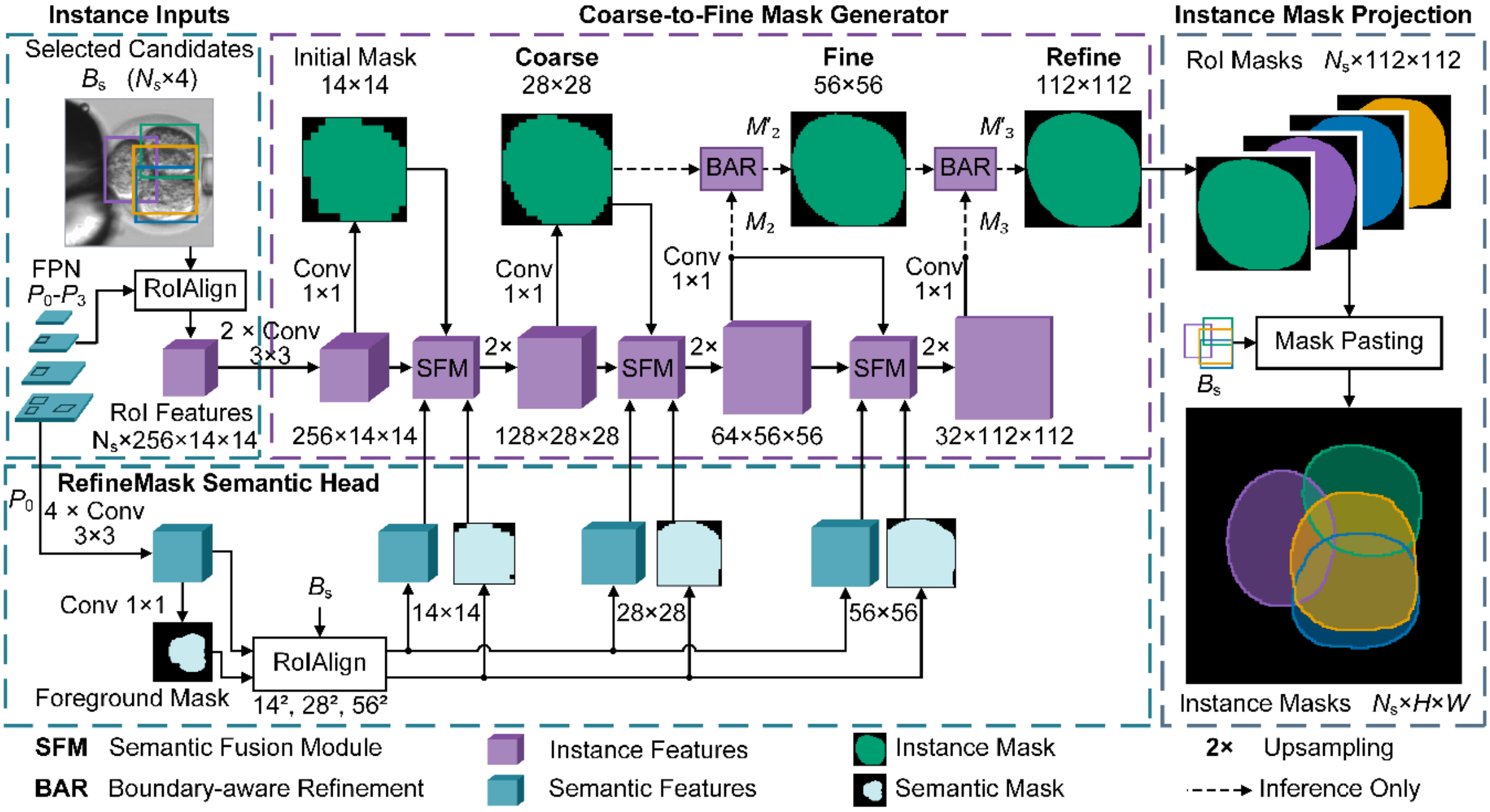

Fig. 6. Architecture of the coarse-to-fine mask generator based on RefineMask. RoIAlign extracts instance features from the selected candidate boxes. Three successive semantic fusion modules (SFMs) integrate instance features with high-resolution semantic features to progressively refine the initial masks from 14 × 14 to 112 × 112 pixels. Boundary-aware refinement (BAR) is applied at the last two stages during inference. The refined RoI masks are independently projected onto the image plane to generate the final instance masks.

A RefineMask semantic head is applied and provides auxiliary foreground information for instance mask refinement, while the parallel semantic segmentation branch predicts four semantic classes for the entire biopsy scene. The internal semantic head of RefineMask extracts high-resolution features from $P_0$ and predicts a foreground probability map. At each stage, RoIAlign samples the semantic features and foreground probabilities within the selected region. The SFM combines them with the instance features and instance mask probabilities at the same resolution. The fused features are then upsampled by a factor of two. During inference, boundary-aware refinement (BAR) updates the instance mask along the predicted blastomere contour at the last two stages. The resulting instance mask probabilities are mapped back to the original image and thresholded independently for each blastomere. Thus, a pixel in an overlapping region may belong to more than one blastomere.

In robotic embryo biopsy, the positions of the holding and biopsy pipettes relative to the zona pellucida and individual blastomeres are important for manipulation. A parallel semantic segmentation branch is therefore introduced to segment these structures across the entire image.

As shown in Fig. 3, features $P_0$ to $P_3$ from the shared FPN are used for semantic segmentation. Each feature map is projected to 32 channels through a $1 \times 1$ convolutional layer. Features from $P_1$ to $P_3$ are upsampled to the resolution of $P_0$, and the concatenated multiscale features are fused through two $3 \times 3$ convolutional layers. A final $1 \times 1$ convolutional layer with a sigmoid function generates four semantic probability maps corresponding to the overall blastomere region, the zona pellucida, the holding pipette, and the biopsy pipette. The overall blastomere region is supervised using the union of the ground-truth instance masks. Binary cross-entropy loss and soft Dice loss are employed to supervise semantic segmentation.

### *3.5. SAIS-Net training*

SAIS-Net is trained separately on the EmbryoBiopsy and CleavageEmbryo datasets. Cascade R-CNN and the RefineMask-based coarse-to-fine mask generator are first trained using their original detection and segmentation losses. Candidate region assignments are then obtained to train the structure-aware encoder and quality estimator. For the EmbryoBiopsy dataset, experts assign candidate regions from 116 training images to individual blastomeres or mark them as invalid or uncertain. Uncertain candidate regions are excluded from direct supervision. During selection learning, additional assignments are generated from the instance annotations when the joint IoU $J_{iu}$ in Eq. (3) is at least 0.50. Expert assignments are retained, and ambiguous assignments are excluded from positive identity supervision. For the CleavageEmbryo dataset, candidate region assignments are derived from the instance annotations.

For the EmbryoBiopsy dataset, the identity embeddings are initially learned using reference sets of candidate regions labeled by the experts. The target for the identity term $r_i(Y)$ is zero if the reference set $Y$ already contains a candidate region of the same blastomere and one otherwise. During selection learning, the identity loss $\mathcal{L}_{\mathrm{id}}$ encourages high identity similarity $K_{ij}$ between candidate regions of the same blastomere and low identity similarity between candidate regions of different blastomeres. The quality score $q_i$ is initially supervised using the box IoU with the assigned blastomere. The structure-aware representation learning and region quality estimation modules are jointly fine-tuned with the last stage of ResNet-50 and the FPN before selection learning. For the CleavageEmbryo dataset, the backbone and FPN are kept fixed during training of the two modules.

During selection learning, we compute the selection losses along two equally weighted sequences of selected sets. The first follows the greedy selection order. The second visits annotated blastomeres in random order and selects one candidate region with high selection gain per blastomere from the candidate regions whose joint IoU is within 0.05 of the highest joint IoU for that blastomere.

For each blastomere not yet represented in the selected set $Y$, a coverage loss $\mathcal{L}_{\mathrm{cov}}$ encourages at least one of its candidate regions to attain a target log selection gain determined by its highest joint IoU. A duplicate loss $\mathcal{L}_{\mathrm{dup}}$ reduces the selection gains of remaining candidate regions corresponding to blastomeres already represented in $Y$. A quality bound loss $\mathcal{L}_{\mathrm{bound}}$ penalizes excessive selection gains of candidate regions with low joint IoUs. For candidate regions assigned to the same blastomere, a representative region loss $\mathcal{L}_{\mathrm{rep}}$ favors those with a joint IoU of at least 0.75 over those with a joint IoU below 0.75.

These four losses are computed using the logarithm of the selection gain $\Delta_i(Y)$ in Eq. (5). The duplicate loss $\mathcal{L}_{\mathrm{dup}}$ is optimized through the identity term $r_i(Y)$, while the quality bound loss $\mathcal{L}_{\mathrm{bound}}$ and representative region loss $\mathcal{L}_{\mathrm{rep}}$ are optimized through the quality score $q_i$. The overall loss for selection learning is

$$\mathcal{L}_{sel} = \mathcal{L}_{p} + \mathcal{L}_{q} + \mathcal{L}_{id} + \mathcal{L}_{\text{cov}} + \frac{1}{2}(\mathcal{L}_{dup} + \mathcal{L}_{bound} + \mathcal{L}_{rep}) \tag{6}$$

During selection learning, only the parameters of the structure-aware encoder and quality estimator are updated. The parallel semantic segmentation branch is trained on the EmbryoBiopsy dataset with the shared feature extractor and instance segmentation branch fixed.

# 4. Experiments and results

We evaluated the instance segmentation performance of SAIS-Net on the EmbryoBiopsy and CleavageEmbryo datasets. Ablation studies were conducted to investigate the contributions of the proposed modules, and the parallel semantic segmentation branch was evaluated on the EmbryoBiopsy dataset.

## *4.1. Datasets*

We used two datasets of cleavage-stage embryos, namely the self-built EmbryoBiopsy dataset of mouse embryos and the public CleavageEmbryo dataset of human embryos.

### *4.1.1. Self-built EmbryoBiopsy dataset*

The image data for this study were acquired from standardized mouse embryo biopsy procedures. These experiments were conducted to establish an image segmentation dataset by following the clinical biopsy procedure, and embryo specimens were obtained through mouse experiments. All experimental protocols involving animals were performed in accordance with institutional guidelines.

Zygotes were obtained from super-ovulated female C57BL/6J mice (8 to 12 weeks old) mated with males of the same strain. The collected zygotes were placed in KSOM embryo culture medium and incubated in a humidified triple gas incubator (CHSQ-50-III, Shanghai Chuanhong Laboratory Instrument Co., Ltd., China) at 37°C with 5% $CO_2$. Incubation continued until embryos reached the target cleavage stages (2-cell, 4-cell, and 8-cell stages), as shown in Fig. 7. Holding pipettes and biopsy pipettes were fabricated according to clinical standards. These robotic micromanipulation end-effectors were prepared using pullers (PC-100, Narishige, Japan; PL-200, MPI, China) and microforges (MF-2, Narishige, Japan; PGF-22C, MPI, China).

The biopsy manipulation was performed on an embryo biopsy platform based on a bright-field micromanipulation vision system, as shown in Fig. 8. The platform consisted of an inverted bright-field microscope (Ti2-U, Nikon, Japan) integrated with a focusing motor, a microinjection pump, and robotic micromanipulators (MPC-385-2, Sutter, USA), holding pipettes for embryo immobilization and biopsy pipettes for blastomere extraction. An experienced embryologist performed the complete embryo biopsy procedure.

The entire procedure was recorded using the microscope equipped with a 20× objective and an sCMOS camera (CS2100M-USB, Thorlabs, USA). The system was integrated with Hoffman modulation contrast to enhance the visualization of low-contrast structures, such as the zona pellucida and cellular contours. High-resolution static images were captured at key procedural steps to ensure coverage of critical phases, including robotic micromanipulator end-effector approach, contact, manipulation, and retraction.

Data Annotation and Dataset Preparation:

The acquired raw images were independently annotated at the pixel level by two senior embryology experts. Annotation categories include the following. Biological components include the overall blastomere region, individual blastomeres, and the zona pellucida. Robotic micromanipulation end-effectors include the holding pipette and the biopsy pipette. For annotations where discrepancies existed, a third expert arbitrated to determine the final ground truth. This ensured annotation accuracy and consistency. Each blastomere was annotated over its entire region, including the portions overlapping adjacent blastomeres.

The dataset used in this study comprises 493 images with 2,016 annotated blastomeres. The images were stratified by blastomere count, with visually identified near-duplicates assigned to the same subset. The training, validation, and test sets contain 345, 74, and 74 images with 1,409, 301, and 306 annotated blastomeres, respectively.

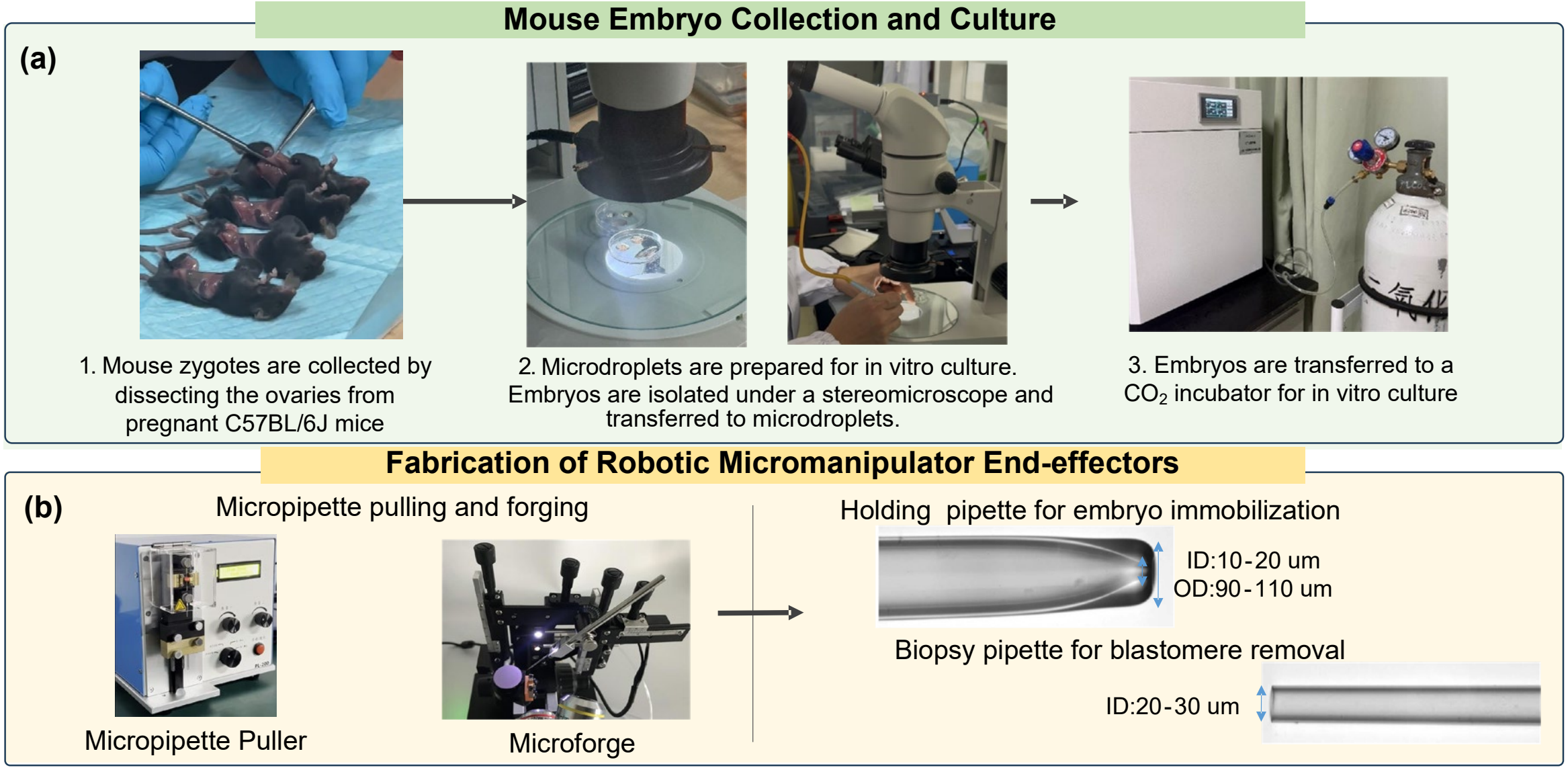

Fig. 7. Mouse embryo culture and micropipette fabrication for the self-built EmbryoBiopsy dataset. (a) Collection and culture of C57BL/6J mouse embryos at the 2-cell, 4-cell, and 8-cell stages. (b) Fabrication of holding and biopsy pipettes using a micropipette puller and a microforge. The holding pipette immobilizes the embryo, and the biopsy pipette extracts blastomeres.

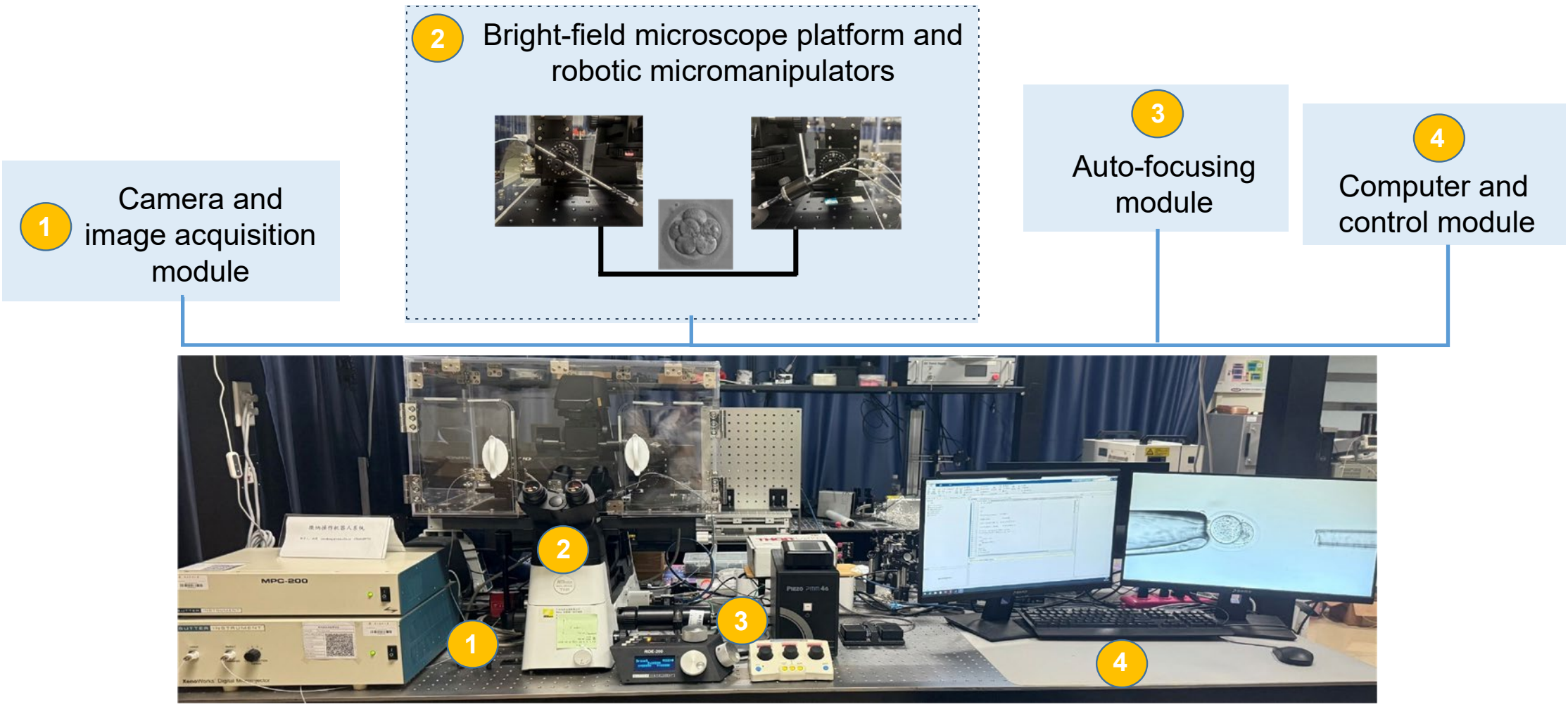

Fig. 8. Bright-field microscopic imaging platform for robotic embryo biopsy. The platform comprises (1) a camera and image acquisition module, (2) an inverted bright-field microscope with Hoffman modulation contrast and robotic micromanipulators, (3) a focusing module, and (4) a computer and control module.

#### *4.1.2. CleavageEmbryo dataset*

The public CleavageEmbryo dataset was used as an external benchmark for blastomere instance segmentation. The dataset contains 1548 images extracted from time-lapse recordings of human cleavage-stage embryos, each with a resolution of $800 \times 800$ pixels. The original annotations include individual blastomeres and fragments; only the blastomere masks were used for instance segmentation in this study. Images were grouped by acquisition and well, with duplicate images assigned to the same subset. The training and validation sets consist of 1232 and 316 images with 7144 and 1593 annotated blastomeres, respectively.

### *4.2. Experimental Settings*

#### *4.2.1. Implementation Details*

SAIS-Net was implemented in PyTorch using the MMDetection framework. ResNet-50 was adopted as the backbone, followed by an FPN with 256 output channels at each pyramid level. The structure-aware encoder employed four attention heads with a feature dimension of 128. The input resolutions for the EmbryoBiopsy and CleavageEmbryo datasets were $1600 \times 900$ and $900 \times 900$ pixels, respectively. The detector was initialized from a Cascade Mask R-CNN pretrained on COCO (Lin et al., 2014).

For EmbryoBiopsy, Cascade R-CNN and the RefineMask-based coarse-to-fine mask generator were trained for 36 and 12 epochs, respectively. The structure-aware encoder and quality estimator were trained for 36 epochs using AdamW with an initial learning rate of $10^{-4}$, followed by eight epochs of joint fine-tuning with the last stage of ResNet-50 and the FPN at a learning rate of $10^{-6}$ for the shared layers. Selection learning was performed for nine epochs with an initial learning rate of $2 \times 10^{-4}$. The parallel semantic segmentation branch was trained for 18 epochs. For the CleavageEmbryo dataset, Cascade R-CNN and RefineMask were trained for 10 and four epochs, respectively, and the structure-aware representation learning and region quality estimation modules for three epochs, followed by three epochs of selection learning with the shared features fixed.

#### *4.2.2. Baseline Models*

We compared SAIS-Net with 11 existing instance segmentation methods. General instance segmentation methods included Mask R-CNN (He et al., 2017), Cascade Mask R-CNN (Cai and Vasconcelos, 2021), and Mask2Former (Cheng et al., 2022). Methods for overlapping or occluded objects included ORCNN (Follmann et al., 2019), BCNet (Ke et al., 2021), AISFormer (Tran et al., 2022), ShapeFormer (Tran et al., 2024), and Mask R-CNN with Adaptive NMS (Liu et al., 2019), referred to as Adaptive NMS in the comparisons. We also evaluated DoNet (Jiang et al., 2023) and GAInS (Liu et al., 2024) for biomedical instance segmentation, and the method of Sun et al. (2026) for overlapping blastomeres, referred to as Dual-branch Mask R-CNN in the comparisons.

All baseline methods were trained for 10,000 iterations using ImageNet-pretrained ResNet-50 backbones, AdamW, a batch size of two, and random horizontal flipping. The same data splits and network input resolutions were used for all methods on each dataset.

#### *4.2.3. Evaluation Metrics*

Instance segmentation performance was evaluated using average precision (AP) and average recall (AR) following the COCO protocol. AP and AR were averaged over mask intersection over union (IoU) thresholds from 0.50 to 0.95 at intervals of 0.05. $\mathrm{AP}_{50}$ and $\mathrm{AP}_{75}$ were reported at IoU thresholds of 0.50 and 0.75, respectively, and AR was calculated with a maximum of 100 predictions per image (AR@100). All masks were evaluated at the original image resolution. For ranked evaluation of SAIS-Net, candidate regions with positive selection gains were retained, with their gains divided by the constant e as prediction scores.

To further evaluate instance segmentation performance under different degrees of overlap, for each blastomere the overlap score is calculated as

$$s_i = \frac{\sum_{j \neq i} \left| M_i \bigcap M_j \right|}{\left| M_i \right|} \tag{7}$$

where $M_i$ denotes the ground-truth mask of a blastomere, $M_j$ denotes the ground-truth mask of another blastomere in the same image, and $|\cdot|$ denotes the mask area. Based on the overlap scores, the blastomeres in each evaluation set were sorted in ascending order and divided into three equal-sized groups corresponding to low, medium, and high overlap. Each group contains 102 blastomeres on the EmbryoBiopsy dataset and 531 blastomeres on the CleavageEmbryo dataset. AP and AR were calculated for each group.

For semantic segmentation, the Dice coefficient and IoU were adopted to evaluate segmentation performance.

## *4.3. Comparison with State-of-the-Art Models*

### *4.3.1. Quantitative Results*

Table 1 summarizes the quantitative comparison results on the EmbryoBiopsy and CleavageEmbryo datasets. Mask R-CNN and Cascade Mask R-CNN achieved relatively low AP and AR on the EmbryoBiopsy dataset. Adaptive NMS improved the AR of Mask R-CNN from 74.12% to 78.04% on the EmbryoBiopsy dataset, but not on the CleavageEmbryo dataset, where AR decreased from 81.82% to 80.99%. Among the methods for overlapping objects, BCNet achieved competitive performance on the CleavageEmbryo dataset, particularly in $AP_{75}$. Dual-branch Mask R-CNN, which learns overlap and boundary information for semitransparent blastomeres, achieved the highest overall AP and AR among the baselines on both datasets.

Table 1. Quantitative comparison of blastomere instance segmentation performance and computational efficiency of different methods on EmbryoBiopsy and CleavageEmbryo datasets.

| Method | EmbryoBiopsy dataset | | | | CleavageEmbryo dataset | | | | Parameters (M) | FPS | |
|---|---|---|---|---|---|---|---|---|---|---|---|
| | AP | $AP_{50}$ | $AP_{75}$ | AR | AP | $AP_{50}$ | $AP_{75}$ | AR | | EB | CE |
| Mask R-CNN | 70.84 | 95.98 | 83.47 | 74.12 | 77.89 | 96.03 | 91.38 | 81.82 | 43.92 | 25.92 | 40.63 |
| Cascade Mask R-CNN | 69.53 | 92.38 | 84.05 | 72.71 | 78.23 | 95.35 | 92.16 | 82.28 | 71.72 | 23.79 | 34.93 |
| ORCNN | 68.61 | 93.23 | 82.97 | 71.73 | 74.76 | 96.24 | 88.66 | 78.77 | 46.54 | 25.72 | 42.55 |
| BCNet | 70.23 | 92.65 | 87.55 | 74.74 | 80.09 | 97.85 | 93.54 | 84.21 | **38.36** | **26.80** | **43.72** |
| AISFormer | 69.90 | 92.66 | 84.09 | 72.81 | 73.40 | 94.01 | 86.99 | 77.18 | 45.52 | 24.83 | 38.77 |
| DoNet | 70.06 | 94.04 | 85.92 | 73.40 | 77.28 | 95.59 | 90.43 | 80.87 | 73.35 | 24.91 | 39.55 |
| Adaptive NMS | 72.79 | 96.94 | 86.63 | 78.04 | 76.99 | 95.20 | 90.58 | 80.99 | 44.04 | 24.30 | 36.88 |
| GAInS | 69.33 | 91.59 | 81.67 | 72.61 | 76.77 | 95.42 | 90.76 | 80.83 | 52.44 | 25.12 | 39.72 |
| ShapeFormer | 71.62 | 94.18 | 85.83 | 74.90 | 78.72 | 96.73 | 91.01 | 83.04 | 62.81 | 22.17 | 31.71 |
| Mask2Former | 70.40 | 95.98 | 82.15 | 75.62 | 71.38 | 93.62 | 83.38 | 77.09 | 43.95 | 14.60 | 26.03 |
| Dual-branch Mask R-CNN | 75.30 | 97.01 | **90.37** | 82.75 | 80.96 | 97.72 | 93.39 | 86.10 | 50.62 | 22.40 | 32.38 |
| SAIS-Net (Ours) | **76.03** | **97.72** | 90.14 | **83.95** | **82.53** | **98.50** | **94.70** | **87.70** | 73.97 | 19.11 | 27.70 |

SAIS-Net achieved the highest overall AP and AR on both datasets. On the EmbryoBiopsy dataset, SAIS-Net achieved an AP of 76.03% and an AR of 83.95%, outperforming Dual-branch Mask R-CNN by 0.73 and 1.20 percentage points, respectively. On the CleavageEmbryo dataset, SAIS-Net achieved an AP of 82.53% and an AR of 87.70%, outperforming Dual-branch Mask R-CNN by 1.57 and 1.60 percentage points, respectively. SAIS-Net also achieved the highest $\mathrm{AP}_{50}$ on both datasets, with 97.72% on EmbryoBiopsy and 98.50% on the CleavageEmbryo dataset. On EmbryoBiopsy, SAIS-Net achieved an $AP_{75}$ of 90.14%, comparable to the 90.37% achieved by Dual-branch Mask R-CNN. On the CleavageEmbryo dataset, SAIS-Net achieved the highest $AP_{75}$ of 94.70%. These results show that SAIS-Net improves recall while maintaining accurate instance segmentation.

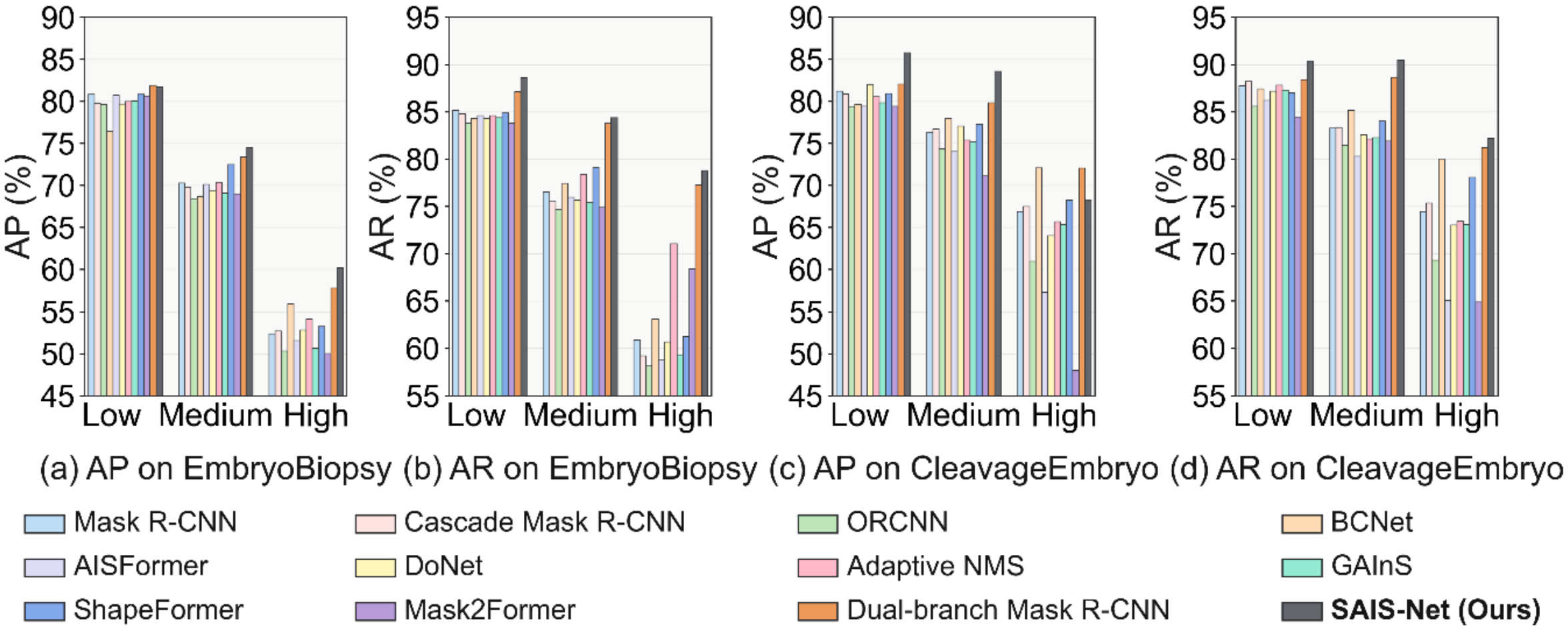

Fig. 9. Quantitative comparison of blastomere instance segmentation performance under different degrees of overlap. (a) Average precision (AP) on the EmbryoBiopsy dataset. (b) Average recall (AR) on the EmbryoBiopsy dataset. (c) AP on the CleavageEmbryo dataset. (d) AR on the CleavageEmbryo dataset. Blastomeres in each evaluation set are divided into three equal-sized groups according to their overlap scores, corresponding to low, medium, and high overlap. Each group contains 102 blastomeres on the EmbryoBiopsy dataset and 531 blastomeres on the CleavageEmbryo dataset.

Figure 9 compares AP and AR under different degrees of blastomere overlap. Both metrics generally decreased as overlap increased.

SAIS-Net achieved the highest AR across all three overlap groups on both datasets. On the EmbryoBiopsy dataset, SAIS-Net achieved an AP of 60.22% and an AR of 78.82% in the high-overlap group, exceeding Dual-branch Mask R-CNN by 2.44 and 1.57 percentage points, respectively. On the CleavageEmbryo dataset, SAIS-Net achieved the highest AR of 82.22% in the high-overlap group, while its AP of 68.26% was lower than the 72.08% achieved by Dual-branch Mask R-CNN. These results indicate that the main advantage of SAIS-Net lies in its ability to distinguish individual blastomeres under different degrees of overlap.

#### *4.3.2. Inference speed and model size*

Computational efficiency was evaluated in terms of parameter count and frames per second (FPS). FPS was measured on a single NVIDIA RTX 4090 GPU with a batch size of one at fixed operating points determined on the EmbryoBiopsy validation set. Runtime included image loading and mask encoding.

As shown in Table 1, SAIS-Net contains 73.97 million parameters for instance segmentation and achieves 19.11 FPS and 27.70 FPS on the EmbryoBiopsy and CleavageEmbryo datasets, respectively.

#### *4.3.3. Qualitative Results*

Figure 10 shows qualitative comparison results of SAIS-Net and existing instance segmentation methods on the EmbryoBiopsy and CleavageEmbryo datasets.

In the first row of Fig. 10(a), SAIS-Net and Mask2Former segment two highly overlapping blastomeres individually, whereas Mask R-CNN, Adaptive NMS, and Dual-branch Mask R-CNN miss one of the blastomeres. In the last row of Fig. 10(b), SAIS-Net segments the central blastomere and its neighboring blastomeres individually, whereas Adaptive NMS and Dual-branch Mask R-CNN miss the central blastomere. These cases illustrate the ability of SAIS-Net to distinguish individual blastomeres in overlapping regions.

False positive instances are observed in the results of Mask R-CNN and Mask2Former, as indicated by the yellow arrows in Fig. 10. In addition, Mask2Former produces an inaccurate blastomere contour in the third row of Fig. 10(a), as indicated by the white arrow. In these examples, the instance masks predicted by SAIS-Net are closer to the ground truth.

### *4.4. Ablation Study*

Ablation studies were conducted on the EmbryoBiopsy test set to evaluate the contributions of the structure-aware encoder, quality estimator, and DPP-based instance selector. The baseline consisted of Cascade R-CNN and a RefineMask-based coarse-to-fine mask generator with conventional NMS. For the variants in which a prediction head was removed, the structure-aware representation learning and region quality estimation modules were retrained with the detector and mask head fixed. As shown in Table 2, SAIS-Net improved AP and AR over the baseline by 1.15 and 5.26 percentage points, respectively.

Table 2. Ablation study of the effectiveness of individual components of SAIS-Net on the EmbryoBiopsy test set.

| Dataset | Existence Probability | Identity Embedding | Quality score | DPP Selection | AP (%) | $AP_{50}$ (%) | $AP_{75}$ (%) | AR (%) |
| --- | --- | --- | --- | --- | --- | --- | --- | --- |
| EmbryoBiopsy | – | – | – | – | 74.88 | 97.31 | 87.45 | 78.69 |
| | – | ✓ | ✓ | ✓ | 75.75 | **97.76** | **90.97** | 81.76 |
| | ✓ | – | ✓ | ✓ | 53.63 | 84.14 | 56.90 | 77.94 |
| | ✓ | ✓ | – | ✓ | 73.49 | 96.61 | 88.07 | 83.40 |
| | ✓ | ✓ | ✓ | – | 73.82 | 96.23 | 87.29 | 77.06 |
| | ✓ | ✓ | ✓ | ✓ | **76.03** | 97.72 | 90.14 | **83.95** |

#### *4.4.1. Contributions of existence probabilities and identity embeddings*

To investigate the contribution of the existence probability, we set $p_i = 1$ in the candidate weight $w_i$. As shown in Table 2, incorporating the predicted existence probability $p_i$ improved AP from 75.75% to 76.03% and AR from 81.76% to 83.95%. The principal improvement was observed in AR.

To investigate the contribution of the identity embedding, we replaced the identity kernel $K$ with a Gaussian kernel constructed from normalized box coordinates. As shown in Table 2, using the identity kernel $K$ improved AP from 53.63% to 76.03% and AR from 77.94% to 83.95% compared with the Gaussian kernel.

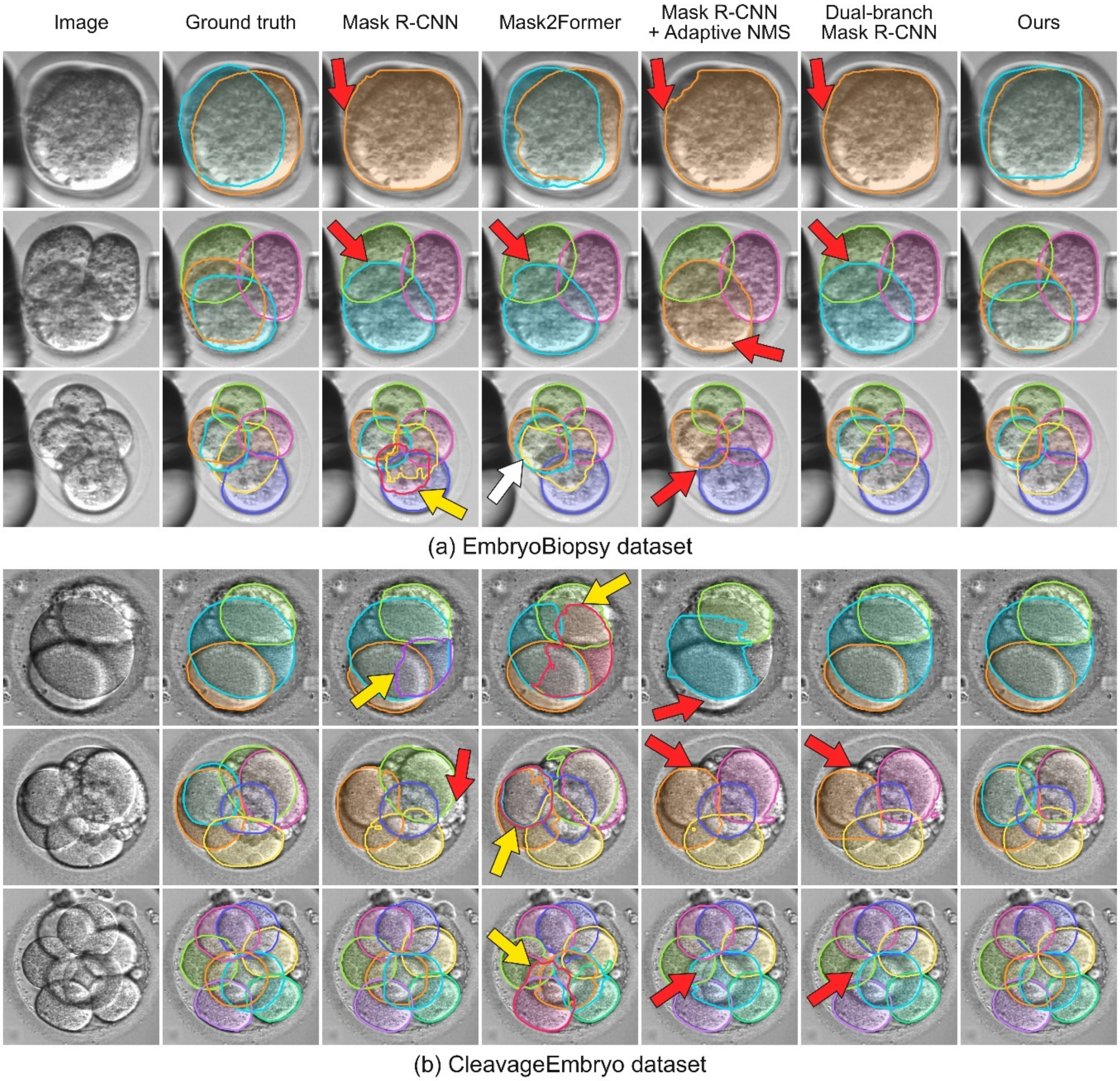

Fig. 10. Qualitative comparison of blastomere instance segmentation results obtained by different methods on (a) the EmbryoBiopsy dataset and (b) the CleavageEmbryo dataset. From left to right, the columns show the original image, ground truth, and segmentation results of Mask R-CNN, Mask2Former, Mask R-CNN with Adaptive NMS, Dual-branch Mask R-CNN, and the proposed SAIS-Net. Different colors represent individual blastomeres. Red arrows indicate missed blastomeres, yellow arrows indicate false positive instances, and the white arrow indicates an inaccurately segmented blastomere contour.

#### *4.4.2. Effectiveness of the quality estimator*

To investigate the contribution of the quality score, we set $q_i = 1$ in the candidate weight $w_i$. As shown in Table 2, incorporating the predicted quality score $q_i$ improved AP and $\mathrm{AP}_{75}$ by 2.54 and 2.07 percentage points, respectively. AR increased from 83.40% to 83.95%. The improvements in AP and $\mathrm{AP}_{75}$ indicate the contribution of region quality estimation to selecting representative regions for mask prediction.

#### *4.4.3. Effectiveness of the DPP-based instance selector*

To investigate the contribution of DPP-based instance selection, we replaced it with pairwise identity suppression while retaining the predicted existence probabilities, identity embeddings, and quality scores. In pairwise identity suppression, a candidate region $i$ is suppressed if its identity similarity $K_{ij}$ to any selected region $j$ is at least 0.40. As shown in Table 2, DPP-based instance selection improved AP and AR by 2.21 and 6.89 percentage points, respectively. The improvement in AR demonstrates the benefit of considering identity diversity across the selected set rather than relying on pairwise identity similarities.

### *4.5. Semantic segmentation*

The parallel semantic segmentation branch was evaluated on the EmbryoBiopsy validation set. The mean Dice coefficient and IoU across the four semantic classes were 95.23% and 91.32%, respectively. The Dice coefficients for the overall blastomere region, zona pellucida, holding pipette, and biopsy pipette were 97.24%, 87.38%, 99.31%, and 96.99%, respectively.

## 5. Discussion

Accurate instance segmentation of overlapping blastomeres is important for robotic embryo biopsy, where the target blastomere must be distinguished from its neighbors. Adaptive NMS and Dual-branch Mask R-CNN adjust suppression thresholds to preserve overlapping blastomeres. However, candidate regions of the same blastomere and those of different blastomeres may exhibit similar spatial overlap. Suppression based solely on spatial overlap may therefore remove candidate regions of different blastomeres or retain redundant candidate regions of the same blastomere.

SAIS-Net addresses these challenges through the complementary functions of the structure-aware encoder, quality estimator, and DPP-based instance selector. As illustrated in Fig. 4, candidate regions with similar spatial overlap may exhibit substantially different identity similarities. By integrating local morphological features with image-level spatial context, the structure-aware encoder provides information for distinguishing redundant candidates from overlapping blastomeres. The quality estimator further evaluates the suitability of candidate regions for mask prediction. The DPP-based instance selector integrates these predictions to balance candidate quality and identity diversity.

The ablation results in Table 2 demonstrate that the learned identity kernel improves AP by 22.40 percentage points compared with the Gaussian kernel constructed from normalized box coordinates. Incorporating the estimated quality score improves $AP_{75}$ by 2.07 percentage points, while DPP-based selection improves AR by 6.89 percentage points compared with pairwise identity suppression. These results suggest that identity modeling, candidate quality estimation, and joint instance selection contribute complementarily to blastomere segmentation.

The lower AP of SAIS-Net in the high-overlap group of the CleavageEmbryo dataset shows that higher AR does not necessarily lead to higher AP. Accurate segmentation of faint and nearly coincident blastomere contours remains challenging. Information from multiple focal planes or successive time-lapse images may help improve segmentation of such blastomeres. For robotic embryo biopsy, the instance masks distinguish individual blastomeres, while the semantic masks of the zona pellucida and the holding and biopsy pipettes provide complementary spatial information. The results on mouse embryo biopsy images and human time-lapse images demonstrate the applicability of SAIS-Net to two embryo imaging datasets. Further evaluation on human embryo biopsy images is needed to establish its performance under clinical imaging and manipulation conditions.

## 6. Conclusion

This study presents SAIS-Net, an integrated instance and semantic segmentation network for robotic cleavage-stage embryo biopsy. The proposed structure-aware encoder combines local morphological features with image-level spatial context to characterize candidate existence and blastomere identity. The quality estimator evaluates the suitability of candidate regions for mask prediction, and the DPP-based instance selector jointly considers existence probabilities, identity similarities, and quality scores to select representative candidates. A coarse-to-fine mask generator subsequently produces individual blastomere masks, while a parallel semantic segmentation branch delineates the overall blastomere region, the zona pellucida, and the holding and biopsy pipettes.

Experiments on the EmbryoBiopsy and CleavageEmbryo datasets demonstrate that SAIS-Net achieves the highest overall AP and AR among the evaluated methods. In particular, SAIS-Net achieves an AP of 76.03% and an AR of 83.95% on the EmbryoBiopsy dataset, and an AP of 82.53% and an AR of 87.70% on the CleavageEmbryo dataset. The proposed framework provides complementary instance-level and semantic information for visual perception in robotic embryo biopsy. Future work will focus on improving segmentation under severe blastomere overlap and evaluating the framework in robotic manipulation tasks.

## Acknowledgment

This work was supported by the National Natural Science Foundation of China (NSFC) under Grant 52305023, the Guangdong Basic and Applied Basic Research Foundation under Grant 2024A1515011979, and by the Medical Scientific Research Foundation of Guangdong Province under Grant A2025172. The authors gratefully acknowledge the above support agencies.